\documentclass[conference]{IEEEtran}
\usepackage{times}
\usepackage[numbers]{natbib}
\usepackage{multicol}
\usepackage{comment}
\usepackage[bookmarks=true,hidelinks]{hyperref}
\usepackage{graphicx,amsmath,amssymb,booktabs,multirow,xcolor,colortbl}
\newcommand{\Teacher}{f^{t}}
\newcommand{\Student}{f^{s}}
\newcommand{\Tactile}{\mathcal{I}}
\newcommand{\Mesh}{\mathcal{M}}
\newcommand{\Aligner}{\mathcal{A}}
\newcommand{\Targets}{\mathcal{G}}

\hypersetup{
  pdfauthor={I-Hsuan Huang, Xiaohao Xu, Xiangdong Wang, Xiaonan Huang, Nima Fazeli},
  pdftitle={AlignTac: Learning Precise Contact Geometry and Pose from Sparse Labels},
  pdfsubject={Robotics},
  pdfkeywords={tactile sensing, pseudo-labeling, registration, calibration}
}
\graphicspath{{figures/}}
\makeatletter
\let\RSSOrigMakeCaption\@makecaption
\long\def\@makecaption#1#2{%
  \ifx\@captype\@IEEEtablestring
    \begingroup\normalfont\footnotesize\upshape\parindent\z@
      \raggedright\noindent #1.\enspace #2\par
    \endgroup\vskip4pt\relax
  \else\RSSOrigMakeCaption{#1}{#2}\fi}
\makeatother
\newif\ifATtopthree
\ATtopthreetrue
\definecolor{ATfirstFill}{HTML}{D8F0E2}
\definecolor{ATfirstInk}{HTML}{124E38}
\definecolor{ATsecondFill}{HTML}{FFF1BD}
\definecolor{ATthirdFill}{HTML}{E9EBEE}
\newcommand{\ATmark}[2]{\begingroup\setlength{\fboxsep}{0pt}%
  \kern-1.5pt\colorbox{#1}{\kern1.5pt\rule[-1.25pt]{0pt}{7.25pt}#2\kern1.5pt}\kern-1.5pt\endgroup}
\DeclareRobustCommand{\ATfirst}[1]{\ATmark{ATfirstFill}{\textcolor{ATfirstInk}{\textbf{#1}}}}
\DeclareRobustCommand{\ATsecond}[1]{\ifATtopthree\ATmark{ATsecondFill}{#1}\else#1\fi}
\DeclareRobustCommand{\ATthird}[1]{\ifATtopthree\ATmark{ATthirdFill}{#1}\else#1\fi}
\DeclareRobustCommand{\ATrankkey}{\ifATtopthree
  \ATfirst{1st}\enspace\ATsecond{2nd}\enspace\ATthird{3rd}%
  \else\ATfirst{best}\fi}

\begin{document}

\title{AlignTac: Learning Precise Contact Geometry \\and Pose from Sparse Labels}

\author{%
\IEEEauthorblockN{I-Hsuan Huang$^{*}$, Xiaohao Xu$^{\dagger *}$, Xiangdong Wang, Xiaonan Huang, Nima Fazeli}
\IEEEauthorblockA{Department of Robotics, University of Michigan, Ann Arbor, MI, USA\\
\texttt{\{ihsuan,xiaohaox,sheldonw,xiaonanh,nfz\}@umich.edu}\\
$^{*}$\,Equal Contribution\qquad $^{\dagger}$\,Project Lead}
}

\maketitle

\begin{abstract}
Vision-based tactile sensors can tell a robot exactly how it touches an object, resolving contact depth, surface normals and object pose at sub-millimeter scale, but learning this perception requires equally precise labels. Standard real-world sensor calibration pipelines derive labels from known object meshes via calibrated robot kinematics, yet calibration is costly and easily invalidated by kinematic errors or hardware changes.
AlignTac turns a few calibrated touches into supervision for unlabeled contacts across sessions and held-out objects.
We pair each calibrated tactile image with many perturbed poses of its object mesh and train an aligner to recover the known contact state.
The aligned mesh supplies depth, normal, and planar pose labels without further kinematic calibration.
Small registration errors harm contact reconstruction more than pose estimation. We therefore supervise pose with every aligned touch and supervise depth and normals only when rendered and observed tactile images agree closely.
After remounting, AlignTac achieves higher contact overlap and lower rotation error with 25 calibrated touches per object (8\% of the original labels) than a predictor trained on the full set.
Adding unlabeled remount images raises direct pose success within $2^\circ$ from 24.5\% to 39.5\%. Reusing the aligner at test time raises success to 91.6\%.
Our code will be released upon acceptance.
\end{abstract}

% ---------------------------------------------------------------------------
% ---------------------------------------------------------------------------
\section{Introduction}
\label{sec:intro}

\begin{figure}[t]
  \centering
  \includegraphics[width=\columnwidth,trim=0 42 0 0,clip]{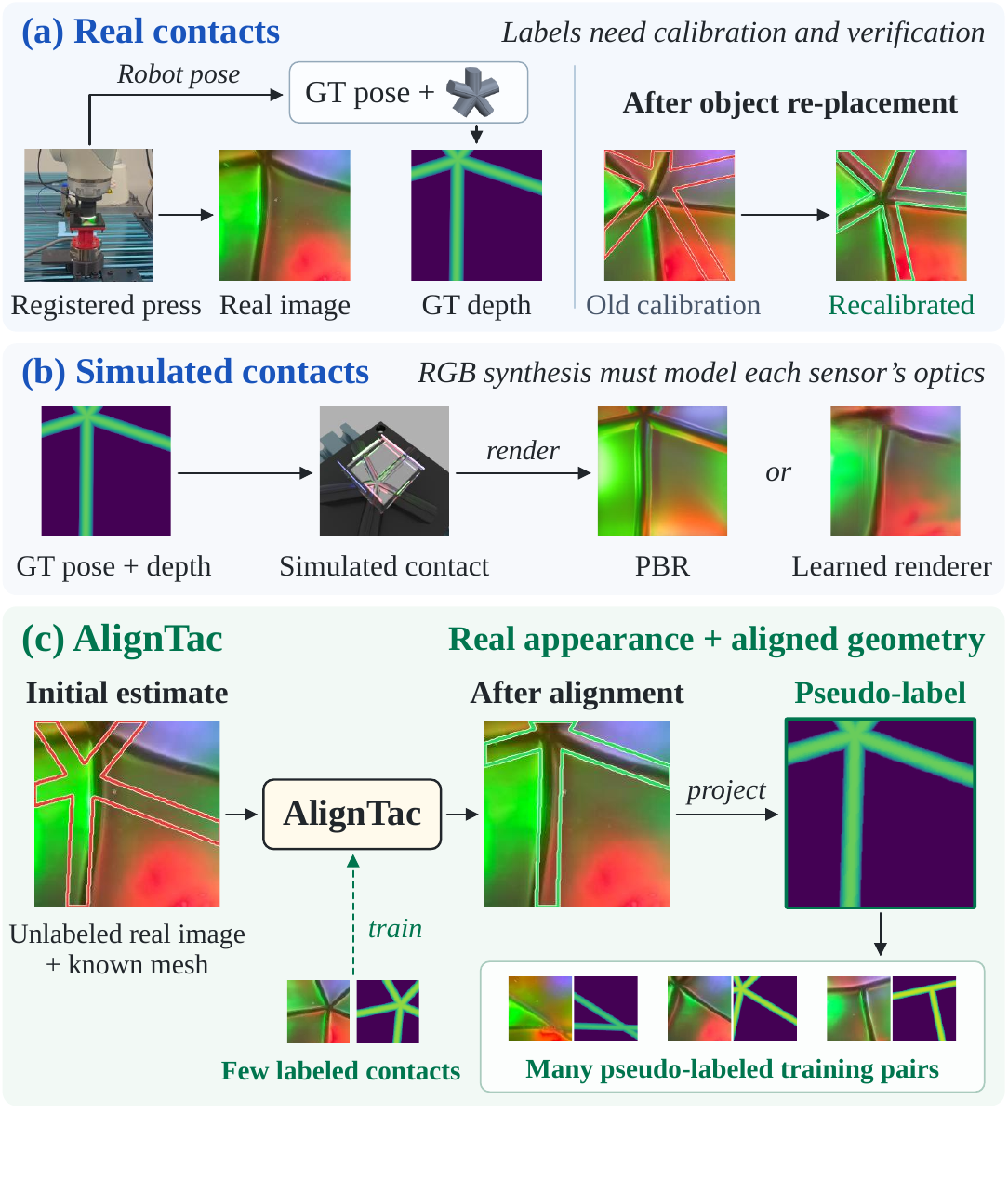}\vspace{-2mm}
  \caption{\textbf{From few real-world calibrated contact labels to aligned geometric supervision.}
    (a)~Calibrated robot kinematics place the mesh at contact state $q^\ast$. Moving the object in its fixture can invalidate that calibration.
    (b)~Simulation supplies exact geometry, but synthesizing tactile RGB requires modeling complex sensor-specific optics with a physics-based rendering (PBR) or learned renderer.
    (c)~AlignTac aligns the known mesh to each unlabeled real tactile image to generate geometric pseudo-labels.}
  \vspace{-2mm}
  \label{fig:teaser}
\end{figure}

Vision-based tactile sensors such as GelSight~\cite{yuan2017gelsight}, GelSlim~\cite{donlon2018gelslim,sipos2024gelslim4}, and DIGIT~\cite{lambeta2020digit} resolve fine-grained 3D contact geometry, enabling in-hand perception for dexterous manipulation~\cite{bauza2023tac2pose,XuZ-RSS-26,MadanR-RSS-26}. Training precise perception models for these tasks requires pixel-aligned contact depth, surface normals, and relative pose labels. As shown in Fig.~\ref{fig:teaser}a, standard sensor calibration pipelines achieve this supervision by pressing the sensor against known objects with a robot arm, relying on calibrated transforms across the robot, mount, gel, and fixture to place the object mesh in the gel frame and render geometric targets, \textit{e.g.}, ground-truth depth maps.

A robot can readily collect more touches, but labeling them depends on this chain of calibrated transforms. Remounting the sensor, replacing a worn gel, or moving a fixture can invalidate the calibration. Even in a fixed setup, kinematic errors can leave the projected mesh misaligned with the observed contact~\cite{franzese2025mukca}. After a remount, the object mesh is still known and the tactile image still records the contact. What is missing is a reliable estimate of the mesh pose in the sensor frame. \emph{Can a few calibrated touches teach a model to align the mesh to new tactile images precisely enough to supervise both contact geometry and pose?}

\begin{figure*}[t]
  \centering
  \includegraphics[width=\textwidth]{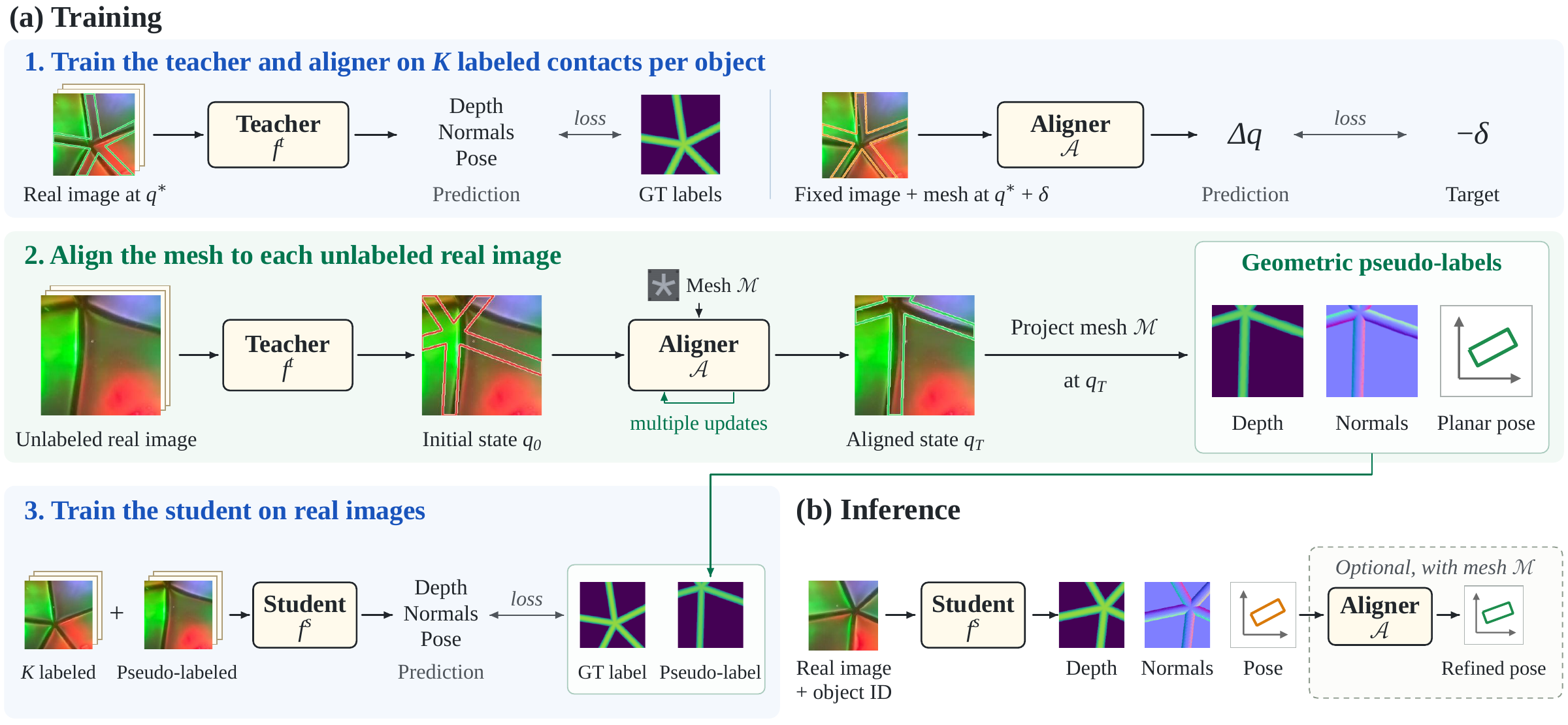}
  \vspace{-16pt}
  \caption{\textbf{AlignTac overview.}
    (a)~ Step 1: ~With $K$ calibrated contacts per object, we train an initial predictor (teacher $f^{t}$) and a residual aligner $\mathcal{A}$. The aligner learns to correct mesh-state perturbations $\delta$ while the real image stays fixed.
    Step 2: ~For each unlabeled image, $\mathcal{A}$ refines the teacher's initial state $q_0$ to $q_T$. The aligned state supplies planar pose, and projecting mesh $\mathcal{M}$ at $q_T$ supplies depth and normals.
    Step 3: ~The final predictor (student $f^{s}$) trains on calibrated and pseudo-labeled real images, supplemented by synthetic renders.
    (b)~At inference, $f^{s}$ predicts depth, normals, and pose from the tactile image and object identity. With the mesh available, $\mathcal{A}$ can further refine the pose through test-time alignment (TTA).}
  \label{fig:method}\vspace{-3mm}
\end{figure*}

As illustrated in Fig.~\ref{fig:teaser}b, simulation offers another way to generate labeled contacts. Simulators and learned renderers pair tactile images with exact geometric labels~\cite{wang2022tacto,si2022taxim,chen2023tacchi,agarwal2021simulation,chen2022cyclegan,church2022tactile,agarwal2025modularized}, but reproducing real illumination, reflectance, and gel deformation across new contacts remains difficult. Self-training and mean teacher methods use real images~\cite{lee2013pseudo,xie2020noisy,tarvainen2017mean,arazo2020pseudo}, but can propagate errors from a predictor trained on few labels. Registering a known mesh to predicted depth with ICP~\cite{besl1992method} introduces a geometric constraint, yet the fit still depends on the accuracy of the predicted contact boundary.

AlignTac \textbf{learns to register a known mesh directly to the observed tactile image}, as shown in Fig.~\ref{fig:teaser}c. Following render-and-compare refinement~\cite{li2018deepim,wang2020self6d}, we hold each calibrated image fixed, perturb the mesh pose, and train an aligner to recover the calibrated contact state. Each labeled touch thus provides many examples of how to correct a misalignment. For an unlabeled touch, a predictor trained on the calibrated set supplies an initial state, which the aligner refines against the real image. The refined state supplies a planar pose label, and projecting the mesh at that state yields depth and surface normal labels without recorded robot poses.

The precision required of this alignment depends on what the contact will supervise. A mesh can be close to the true pose while a narrow contact ridge still projects onto the wrong pixels. In our controlled study, small offsets in the training labels substantially reduce test contact IoU while only slightly increasing mean rotation error (Table~\ref{tab:labels}). We therefore use every aligned contact to supervise pose. For depth and normals, we retain the half of each object's contacts whose rendered tactile images most closely match the observations.

\noindent\textbf{Our main contributions are as follows.}
\begin{itemize}
  \item \textbf{Recalibration-free supervision.} AlignTac learns mesh-to-image registration from a small calibrated set and uses it to label new touches. The same aligner can refine predicted poses at test time.
  \item \textbf{Task-specific use of aligned contacts.} We quantify how label misregistration affects contact reconstruction and pose estimation, and use render agreement to select reliable dense labels while retaining all aligned contacts for pose.
  \item \textbf{Label efficiency after remounting.} With 8\% of the original calibrated labels, AlignTac achieves higher post-remount contact IoU and lower mean rotation error than a predictor trained on the full calibrated set.
\end{itemize}

% ---------------------------------------------------------------------------
\section{Problem Statement and Hypotheses}
\label{sec:hyp}

\subsection{Problem Setting}
\textbf{Contact state.} Each sample records a contact in a tactile RGB image $\Tactile$ with known object identity $o$ and 3D mesh $\Mesh_o$. For a planar press, the contact state is $q=(\theta,x,y,z)$, denoting in-plane rotation $\theta$, translation $(x,y)$, and indentation $z$. At state $q$, $\Targets(\Mesh_o,q)$ produces pixelwise depth and surface normal maps (dense targets) and a planar pose target.

\textbf{Calibrated and unlabeled pools.} An initial calibrated session supplies trusted states $q^\ast$ for $K$ samples per object, alongside a large pool of unlabeled real images with known object identities. In practice, recorded robot kinematics relate to the true contact state by
\begin{equation}
q_\mathrm{rec}=q^\ast+\epsilon,
\label{eq:rec}
\end{equation}
where unknown calibration error $\epsilon$ reflects persistent kinematic bias and shifts from sensor remounting or fixture movement, rendering $q_\mathrm{rec}$ stale or unavailable. We use the calibrated set and unlabeled contacts from initial, remounted, or unseen-object sessions to train a predictor $f(\Tactile,o)\mapsto(\hat d,\hat n,\hat p)$ for depth, normals, and pose without recalibration.

\subsection{Hypotheses}
We evaluate AlignTac across four hypotheses:

\noindent\textbf{H1 (Direct mesh-to-image alignment).} From the same initial state, an aligner trained on mesh perturbations in tactile RGB space achieves lower registration error than baselines.

\noindent\textbf{H2 (Confidence-gated dense supervision).} Residual registration errors harm dense prediction far more than pose estimation; render-agreement gating identifies accurate dense targets while the full aligned pool improves pose prediction.

\noindent\textbf{H3 (Recalibration-free {adaptation and scaling}).} AlignTac preserves registration accuracy under large offsets $\epsilon$, {enabling recalibration-free adaptation after sensor remounting, higher label efficiency at low calibrated budgets, and pseudo-labeling of held-out objects with known meshes.}

\noindent\textbf{H4 (Test-time alignment across predictors).}
Given a known object mesh and a predicted initial pose, the same fixed aligner improves pose estimates {across different predictors}.

% ---------------------------------------------------------------------------
\section{Method}
\label{sec:method}

\subsection{Pipeline Overview}
As shown in Fig.~\ref{fig:method}, AlignTac scales a small calibrated set into accurate supervision in three stages without further calibration or recorded robot poses. First, $K$ calibrated samples per object train three seed models: a labeled-only \emph{teacher} $\Teacher$ predicting initial contact states {$q_0$}, a mesh-to-image aligner $\Aligner$ refining candidate mesh states against tactile RGB, and a renderer $R_K$ synthesizing tactile RGB from mesh depth. Second, on unlabeled images, $\Aligner$ refines the teacher's initial state $q_0$ to $q_T$, and the registered mesh yields pose, depth, and normal pseudo-labels; all aligned samples supervise pose, whereas the top half per object ranked by render agreement with $R_K$ also supervises depth and normals. Third, the \emph{student} $\Student$ trains on calibrated labels, pseudo-labeled real images, and $R_K$ synthetic renders. At inference (Fig.~\ref{fig:method}b), $\Student$ predicts depth, normals, and pose, and $\Aligner$ refines the pose via TTA when $\Mesh_o$ is available.

\subsection{Learning Mesh Alignment}
The aligner $\Aligner$ takes the real tactile RGB image $\Tactile$ and rendered mesh depth $D(\Mesh_o,q)$ at candidate state $q$. Holding $\Tactile$ fixed, we sample a mesh-state perturbation $\delta$ around calibrated state $q^\ast$ and supervise the inverse correction $-\delta$:
\begin{equation}
\mathcal{L}_{\Aligner}=\ell\big(\Aligner(\Tactile,D(\Mesh_o,q^\ast+\delta)),\,-\delta\big),
\label{eq:align_loss}
\end{equation}
where $\ell$ measures correction error. Resampling $\delta$ reuses each calibrated image across diverse spatial offsets while preserving authentic sensor illumination, gel deformation, and noise. Starting from $q_0$, $T$ iterative updates refine alignment:
\begin{equation}
q_{t+1}=q_t+\Aligner\big(\Tactile,D(\Mesh_o,q_t)\big),\quad t=0,\dots,T{-}1.
\label{eq:align_update}
\end{equation}

\subsection{Generating and Filtering Pseudo-Labels}
For an unlabeled contact $(\Tactile,o)$, $\Teacher(\Tactile,o)$ initializes $q_0$, and Eq.~\eqref{eq:align_update} registers the mesh to the tactile imprint at $q_T$. All training targets come from this single state, $\tilde y=\Targets(\Mesh_o,q_T)$, ensuring geometric consistency without relying on $q_\mathrm{rec}$.

Because dense targets require sub-millimeter registration (Table~\ref{tab:labels}), we score alignment quality in image space by comparing the tactile RGB rendered by $R_K$ at $q_T$ against observed $\Tactile$ over pixels $u\in\Omega$ and color channels:
\begin{equation}
c=-\frac{1}{3|\Omega|}\sum_{u\in\Omega}\big\lVert R_K(\Mesh_o,q_T)(u)-\Tactile(u)\big\rVert_1 .
\label{eq:conf}
\end{equation}
High render agreement indicates accurate boundary and shading registration. All pseudo-labels supervise pose, while only the top-scoring half {per object} supervises depth and surface normals.

\subsection{Student Training, TTA, and Session Adaptation}
\label{sec:adapt}
We train $\Student$ on the $K$ calibrated samples per object, the aligned real pseudo-labels, and $R_K$ renders sampled within each object's calibrated state range. At inference, AlignTac refines the student's pose by \emph{test-time alignment} (TTA): $\Aligner$ applies $T$ updates (Eq.~\eqref{eq:align_update}) from the predicted pose against $\Mesh_o$. TTA runs the trained aligner forward without updating weights and changes only the pose; depth and normals remain the student's. It can refine any predictor's pose (Sec.~\ref{sec:meshonly}).

Because $\Teacher$, $\Aligner$, and $R_K$ operate in local tactile image space rather than external robot-to-fixture transforms, they remain valid after a sensor remount or fixture shift. After remounting ({session S2}), we apply the {initial-session (S1)} models to pseudo-label and confidence-filter unlabeled S2 images without recalibration, retraining $\Student$ jointly on the S1 calibrated set and S2 pseudo-labels.

\begin{table}[t]
\centering
\caption{\textbf{Train and test contacts by deployment.}
The default budget is $K{=}25$ calibrated contacts per object.
In the held-out-object experiment, the aligner trains on nine of the 12 Sensor~A objects and labels the other three.}
\label{tab:data}
\footnotesize
\setlength{\tabcolsep}{2pt}
\renewcommand{\arraystretch}{1.07}
\begin{tabular*}{\columnwidth}{@{\extracolsep{\fill}}lrrrrr@{}}
\toprule
& & \multicolumn{2}{c}{\textbf{Training contacts}} & \multicolumn{2}{c}{\textbf{Test contacts}} \\
\cmidrule(lr){3-4}\cmidrule(l){5-6}
Split & Objects & Calib. & Unlabeled & Full & Adapt. \\
\midrule
\multicolumn{6}{@{}l}{\textit{Sensor A (GelSlim 5.0)}} \\
S1, initial       & 12 & 300 & 3,367 & 530   & --  \\
S2, remounted     & 12 & --  & 909   & 1,813 & 464 \\
Held-out objects  &  3 & --  & 1,118 & 635   & --  \\
\addlinespace[2pt]
\multicolumn{6}{@{}l}{\textit{Sensor B (GelSlim 4.0)}} \\
Single session    & 12 & 300 & 2,940 & 1,620 & --  \\
\bottomrule
\end{tabular*}
\par\smallskip
\parbox{\columnwidth}{\footnotesize\raggedright
S2 transfer uses the full test set. Only adaptation uses the 909 unlabeled S2 contacts. Its 464 test contacts are held out from training.}
\end{table}

\begin{table*}[t]
\centering
\footnotesize
\setlength{\tabcolsep}{2.8pt}
\renewcommand{\arraystretch}{1.04}
\caption{\textbf{Contact and pose prediction across sensors and sessions.}
Results are averaged over three seeds at $K{=}25$ calibrated contacts per object. S2 evaluates transfer from S1 on all 1,813 remounted contacts. Pose errors are means over test contacts.
Highlights rank direct predictions within each column (\ATrankkey). Dashes indicate the same contact scores as the row above because test-time alignment (TTA) refines pose only.}
\label{tab:main}
\def\ResultHead#1#2{\shortstack[r]{#1\\#2}}
\def\SplitMetrics{\ResultHead{IoU\,$\uparrow$}{\strut} & \ResultHead{cMAE\,$\downarrow$}{(mm)} &
  \ResultHead{Rot.\,$\downarrow$}{($^\circ$)} & \ResultHead{Trans.\,$\downarrow$}{(mm)}}
\begin{tabular*}{\linewidth}{@{}l@{\extracolsep{\fill}}rrrrrrrrrrrr@{}}
\toprule
 & \multicolumn{4}{c}{\textbf{Sensor A, S1}} &
   \multicolumn{4}{c}{\textbf{Sensor A, S2 (remounted)}} &
   \multicolumn{4}{c}{\textbf{Sensor B}} \\
\cmidrule(lr){2-5}\cmidrule(lr){6-9}\cmidrule(l){10-13}
Method & \SplitMetrics & \SplitMetrics & \SplitMetrics \\
\midrule
Labeled only      & 0.909 & 0.084 & 5.66 & \ATsecond{1.14} & 0.845 & 0.140 & 18.95 & \ATsecond{2.03} & 0.849 & \ATthird{0.127} &  \ATsecond{8.62} & \ATfirst{1.17} \\
Self-training     & 0.767 & 0.096 & 7.69 & 1.50 & 0.740 & 0.143 & 22.96 & 2.27 & \ATthird{0.850} & 0.133 & 13.08 & 2.41 \\
Mean teacher      & \ATthird{0.913} & 0.088 & 5.74 & \ATthird{1.16} & \ATthird{0.855} & \ATthird{0.138} & 18.23 & 2.15 & 0.831 & 0.191 & 10.48 & 1.43 \\
Blender (PBR)     & 0.910 & \ATthird{0.082} & \ATsecond{4.63} & 1.23 & 0.851 & 0.142 & \ATthird{11.21} & \ATfirst{1.92} & 0.844 & 0.136 &  \ATthird{8.76} & \ATthird{1.23} \\
Learned renderer  & \ATsecond{0.919} & \ATfirst{0.065} & \ATthird{4.91} & 1.24 & \ATsecond{0.858} & \ATsecond{0.129} & \ATsecond{10.87} & 2.38 & \ATsecond{0.868} & \ATsecond{0.116} & 9.07 & 1.25 \\
\addlinespace[2pt]
AlignTac   (Ours)         & \ATfirst{0.923} & \ATsecond{0.073} & \ATfirst{3.52} & \ATfirst{0.98} & \ATfirst{0.863} & \ATfirst{0.127} & \ATfirst{10.50} & \ATthird{2.14} & \ATfirst{0.895} & \ATfirst{0.089} & \ATfirst{8.18} & \ATsecond{1.18} \\
\midrule
AlignTac + TTA (Ours)   & --- & --- & 0.87 & 0.37 & --- & --- & 4.95 & 1.13 & --- & --- & 1.80 & 0.33 \\
\bottomrule
\end{tabular*}\vspace{-2mm}
\end{table*}

\begin{table}[t]
\centering
\caption{\textbf{Pseudo-label quality and downstream student accuracy on Sensor~A, S1.}
Pseudo-labels are evaluated against ground truth. Students train without synthetic renders and predict directly at test time. Highlights (\ATrankkey) compare full-pool registrations on the left and students outside oracle controls on the right. $\dagger$ The gate row reports the label quality on retained half of each object's contacts. This half supervises dense targets. All aligned contacts supervise pose.}
\label{tab:labels}
\footnotesize
\setlength{\tabcolsep}{1.5pt}
\renewcommand{\arraystretch}{1.05}
\begin{tabular*}{\columnwidth}{@{\extracolsep{\fill}}lrrr@{\hspace{5pt}}rrr@{}}
\toprule
& \multicolumn{3}{c}{\textbf{Pseudo-label quality}} & \multicolumn{3}{c}{\textbf{Student accuracy}} \\
\cmidrule(lr){2-4}\cmidrule(l){5-7}
Label source & IoU$\uparrow$ & cMAE$\downarrow$ & Rot.$\downarrow$ & IoU$\uparrow$ & cMAE$\downarrow$ & Rot.$\downarrow$ \\
\midrule
Labeled only & -- & -- & -- & \ATthird{0.909} & \ATsecond{0.084} & 5.66 \\
\addlinespace[2pt]
\multicolumn{7}{@{}l}{\textit{Controlled offsets on true labels (one seed)}} \\
True labels (oracle) & 0.967 & 0.000 & 0.00 & 0.935 & 0.040 & 2.78 \\
\enspace $+1^\circ$, 0.25\,mm & 0.814 & 0.159 & 0.81 & 0.846 & 0.105 & 2.85 \\
\enspace $+2^\circ$, 0.5\,mm  & 0.674 & 0.274 & 1.62 & 0.677 & 0.137 & 2.93 \\
\enspace $+4^\circ$, 1\,mm    & 0.469 & 0.421 & 3.24 & 0.457 & 0.267 & 3.12 \\
\addlinespace[2pt]
\multicolumn{7}{@{}l}{\textit{Registration from a shared teacher initialization}} \\
Unrefined teacher & 0.671 & \ATsecond{0.115} & 5.76 & 0.767 & 0.096 & 7.69 \\
ICP               & 0.761 & 0.203 & 2.76 & 0.595 & 0.144 & 3.94 \\
Grid search       & \ATthird{0.811} & 0.185 & \ATthird{1.96} & 0.841 & 0.132 & 3.55 \\
Gradient descent  & \ATsecond{0.856} & \ATthird{0.127} & \ATsecond{1.43} & 0.900 & 0.117 & \ATthird{3.47} \\
AlignTac aligner  & \ATfirst{0.897} & \ATfirst{0.097} & \ATfirst{0.95} & \ATsecond{0.913} & \ATthird{0.085} & \ATfirst{3.12} \\
\enspace + gate (top 50\%)$^\dagger$ & \textcolor{gray}{0.922} & \textcolor{gray}{0.083} & \textcolor{gray}{0.42} & \ATfirst{0.919} & \ATfirst{0.077} & \ATsecond{3.18} \\
\bottomrule
\end{tabular*}%\vspace{-4mm}
\par\smallskip
\parbox{\columnwidth}{\footnotesize\raggedright
}
\end{table}

% ---------------------------------------------------------------------------
\section{Experimental Design}
\label{sec:design}

\subsection{Sensors and Evaluation Splits}
We evaluate across two tactile sensors and multiple deployment regimes (Table~\ref{tab:data}). \textbf{Sensor A} (GelSlim~5.0~\cite{wang2026gelslim}) records 12 objects with line, rod, and star geometries, six with rotational symmetry. Session~1 (S1) is the initial calibrated session, while Session~2 (S2) was recorded on a later day after physically remounting the sensor and re-placing all objects without recalibration. \textbf{Sensor B} (GelSlim~4.0~\cite{sipos2024gelslim4}) records 12 objects in one session. Reference contact states for evaluation come from corrected robot kinematics (0.2\,mm repeatability).

\textbf{Zero-shot transfer and S2 adaptation.} On Sensor~A, the \emph{transfer} protocol evaluates S1-trained models directly on all 1,813 S2 contacts. The \emph{adaptation} protocol pseudo-labels 909 unlabeled S2 images without recalibration, retrains $\Student$ alongside the S1 calibrated set, and compares models on a shared held-out subset of 464 S2 contacts.

\subsection{Implementation, Baselines, and Metrics}
\label{sec:implementation}
\textbf{Architecture and budget.} We use $K{=}25$ calibrated labels per object by default (300 on S1, or 8\% of the available calibrated pool) and sweep $K\in\{10,25,50,100\}$ for label efficiency, reporting three-seed means (seed standard deviation $\le 0.01$ IoU and $\le 0.5^\circ$ rotation). $\Aligner$ is an ImageNet-pretrained ResNet-18 taking 4-channel input (tactile RGB and mesh depth), trained for 8,000 steps with smooth-L1 loss under uniform perturbations $\delta$ within $\pm8^\circ$ rotation, $\pm1.5$\,mm translation, and $\pm0.15$\,mm indentation (half scaled to 30\% for fine capture). We use $T{=}6$ updates at inference. $R_K$ is a U-Net trained on the $K$ calibrated samples with L1 and adversarial losses~\cite{church2022tactile}. The aligner is lightweight (11M parameters, a quarter of $R_K$'s compute per pass): it regresses a 4-parameter correction instead of synthesizing an image, trains in 20\,min on one GPU (about 80\,min for $R_K$), and labels S1 in 3\,min. Predictors ($\Teacher$, $\Student$) pair a frozen tactile encoder~\cite{gupta2025sitr} with a DPT depth/normal decoder and an MLP pose head, trained for 150 epochs (with 363 $R_K$ renders per session if used).

\textbf{Baseline methods.} All predictor baselines share the architecture, schedule, and $K$ calibrated labels: \textbf{Labeled only} trains solely on calibrated data; \textbf{Self-training}~\cite{lee2013pseudo} and \textbf{Mean teacher}~\cite{tarvainen2017mean} use model-predicted pseudo-labels or moving-average consistency on unlabeled images; \textbf{Blender (PBR)} and \textbf{Learned renderer} add synthetic renders at random mesh states. AlignTac additionally incorporates aligned real pseudo-labels. For H1, \textbf{ICP}, \textbf{grid search} (cf.\ Tac2Pose~\cite{bauza2023tac2pose}), and \textbf{gradient descent} fit the mesh to the teacher's predicted depth from the same initial state $q_0$.

\textbf{Metrics.} Dense accuracy is measured via \emph{contact IoU} and \emph{contact MAE (cMAE)} (mm within the reference contact region) at lowest validation depth error. Pose accuracy is measured via rotation ($^\circ$), translation (mm), and \emph{pose success} (fraction $<2^\circ$ rotation error) at lowest validation rotation error, reporting means in Table~\ref{tab:main} and medians in Table~\ref{tab:recal}. Pose success after TTA uses the same AlignTac aligner for every model.

% ---------------------------------------------------------------------------
\section{Results}
\label{sec:prelim}

\begin{figure}[t]
  \centering
  \includegraphics[width=\columnwidth]{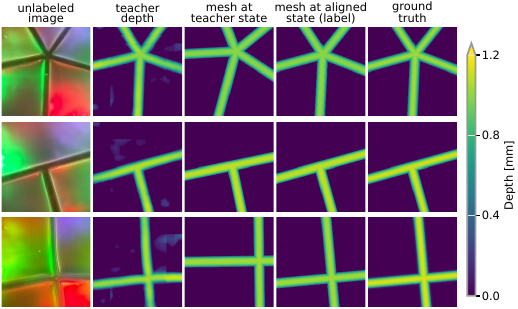}%\vspace{-2mm}
  \caption{\textbf{Mesh-to-image refinement brings contact ridges closer to the reference} (Sensor~A). From left: tactile RGB, teacher depth, mesh depth before and after alignment, and reference depth (mm).}
  \label{fig:align}
\end{figure}

\subsection{H1: Direct RGB-to-Mesh Registration}
\textbf{Direct RGB alignment yields cleaner labels than depth registration.} From the same teacher state ($5.76^\circ$), the aligner cuts label rotation error to $0.95^\circ$, 34\% below gradient descent (Table~\ref{tab:labels}, Fig.~\ref{fig:align}). ICP reduces rotation error ($2.76^\circ$) but drops student IoU from 0.767 to 0.595, because errors in the predicted depth boundaries shift the projected contact.

\begin{figure}[t]
  \centering
  \includegraphics[width=\columnwidth]{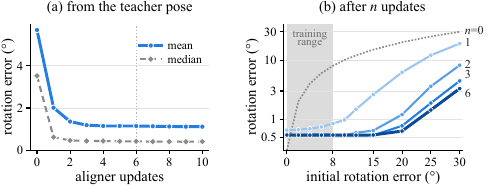}%\vspace{-1mm}
  \caption{\textbf{Rotation correction over successive updates} (Sensor~A, S1, $K{=}25${)}. (a)~Mean and median errors from the teacher pose. The dotted line marks six updates. (b)~Mean error after $n$ updates with rotation, translation, and indentation offsets. Shading marks the rotation training range.}
  \label{fig:conv}
\end{figure}

As shown in Fig.~\ref{fig:conv}(a), mean S1 rotation error falls from $5.7^\circ$ to $1.2^\circ$ after three updates and changes little after six. Fig.~\ref{fig:conv}(b) shows that six updates reduce initial rotation errors of $15^\circ$ and $30^\circ$ to $0.5^\circ$ and $3.3^\circ$, respectively, demonstrating {a wide convergence basin} beyond the $\pm8^\circ$ training range.

\subsection{H2: Label Accuracy and Confidence Gating}
\textbf{Misregistration harms dense targets far more than pose.} Label error of $2^\circ$/0.5\,mm pushes student IoU below labeled-only, while rotation error rises by only $0.15^\circ$ (Table~\ref{tab:labels}), motivating dense filtering alongside full-pool pose supervision.

\textbf{Render confidence isolates accurate dense targets while pool scale drives pose.} Ranking pseudo-labels by render agreement (Eq.~\eqref{eq:conf}) {more than halves pseudo-label rotation error (from $0.95^\circ$ to $0.42^\circ$, Table~\ref{tab:labels})} and reduces outliers $>5^\circ$ from 3.4\% to 0.1\%. Gating improves student IoU by 0.029 at $K{=}10$. Subsampling the unlabeled pool to 25\% leaves {student} IoU unchanged while raising {student} rotation error by $0.5^\circ$, showing that dense prediction depends on label precision whereas pose benefits from sample diversity.

\textbf{Combining real pseudo-labels with synthetic renders generalizes across sensors.} {Even before TTA,} AlignTac has the highest IoU and lowest rotation error on every test set (Table~\ref{tab:main}) and cuts Sensor~B cMAE by 23\% over the best baseline; synthetic renders sharpen S1 depth ({0.073\,mm in Table~\ref{tab:main} vs.\ 0.077\,mm without renders in Table~\ref{tab:labels}}), while aligned real labels improve rotation. 

\begin{table}[t]
\centering
\footnotesize
\setlength{\tabcolsep}{2.2pt}
\renewcommand{\arraystretch}{1.04}
\caption{\textbf{Adaptation after sensor remounting.}
All models are tested on the same 464 held-out Sensor~A S2 contacts. Adaptation adds 909 unlabeled S2 contacts to S1 training. Rotation error is the pre-TTA median. Pose success requires rotation error $<2^\circ$. Rank per column: (\ATrankkey).}
\label{tab:recal}
\begin{tabular*}{\linewidth}{@{}l@{\extracolsep{\fill}}rrrrr@{}}
\toprule
 & \multicolumn{3}{c}{\textbf{Direct prediction}} & \multicolumn{2}{c}{\textbf{Pose success} (\%)\,$\uparrow$} \\
\cmidrule(lr){2-4}\cmidrule(l){5-6}
Training & IoU\,$\uparrow$ & \shortstack[r]{cMAE\,$\downarrow$\\(mm)} &
  \shortstack[r]{Rot.\,$\downarrow$\\($^\circ$)} & Pre-TTA & Post-TTA \\
\midrule
Labeled only           & \ATthird{0.878} & \ATthird{0.124} & \ATthird{12.65} & \ATthird{5.8} & \ATthird{88.2} \\
AlignTac (S1)          & \ATfirst{0.892} & \ATsecond{0.114} & \ATsecond{4.58} & \ATsecond{24.5} & \ATsecond{90.9} \\
\enspace + S2 adaptation & \ATsecond{0.887} & \ATfirst{0.112} & \ATfirst{3.33} & \ATfirst{39.5} & \ATfirst{91.6} \\
\bottomrule
\end{tabular*}
\end{table}

\subsection{H3:{Adaptation, Efficiency, and Cross-Object Scaling}}
\begin{figure}[t]
  \centering
  \includegraphics[width=\columnwidth]{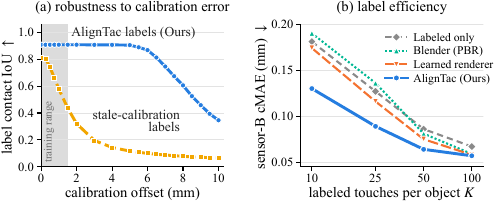}%\vspace{-1mm}
  \caption{\textbf{Calibration drift robustness and label efficiency.} (a)~Training-label IoU (Sensor~A, S1) under planar translation offsets plus $2^\circ$ rotation error; shading marks the aligner's $\pm1.5$\,mm training range. (b)~Sensor~B depth error (cMAE) vs.\ calibrated labels per object $K$ (three-seed mean).}
  \label{fig:offset}
\end{figure}

\textbf{AlignTac preserves label overlap under large offsets.} In Fig.~\ref{fig:offset}a, stale kinematic labels degrade rapidly under imposed offsets, dropping student IoU below labeled-only at 0.5\,mm. Started from the same offset states, the aligner recovers the zero-offset label IoU up to 5\,mm (beyond its $\pm1.5$\,mm training range), and its students are unchanged up to 5\,mm.

\textbf{Unlabeled adaptation boosts post-remount pose without recalibration.} Adding pseudo-labeled S2 contacts raises pre-TTA pose success from 24.5\% to 39.5\% (labeled-only: 5.8\%; Table~\ref{tab:recal}); {the smaller post-TTA gain (90.9\% to 91.6\%) reflects that most S1-only predictions already lie within the aligner's basin, while S2 adaptation substantially improves standalone pose prediction.}

\textbf{AlignTac scales supervision with fewer calibrated labels.} With 8\% of S1 labels, AlignTac outperforms training on all 3,667 S1 labels on S2 ({higher contact IoU and lower rotation error,} $10.50^\circ$ vs.\ $12.87^\circ$) and matches the S1 rotation error of labeled-only training with four times as many labels; its depth gains are largest at low budgets (see Fig.~\ref{fig:offset}b).

\textbf{AlignTac extends supervision to held-out objects with known meshes.}
{Trained on nine Sensor~A objects, the aligner pseudo-labels unlabeled contacts from} the three held-out Sensor~A objects{; the resulting student} reaches $3.08^\circ$ mean rotation error {(vs.\ $4.74^\circ$ for Blender PBR)}, within $0.12^\circ$ of the oracle trained with calibrated contacts from those objects.

\begin{figure}[t]
  \centering
  \includegraphics[width=\columnwidth]{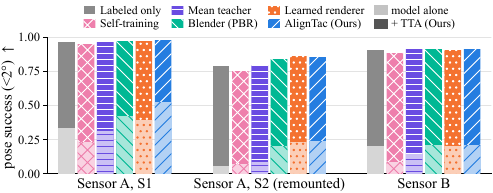}%\vspace{-1mm}
  \caption{\textbf{Pose success before and after TTA} ($K{=}25$, three-seed mean). Light: model prediction; dark: after TTA with the same AlignTac aligner.}
  \label{fig:tta}
\end{figure}

\subsection{H4: Test-Time Alignment Across Predictors}
\label{sec:meshonly}

\textbf{A shared aligner improves pose estimates across predictors.}
For each sensor, we apply the same fixed aligner to each predictor's initial pose. As shown in Fig.~\ref{fig:tta}, pose success improves for every predictor, and the range narrows from roughly 6--52\% before TTA to 75--97\% afterward. {For the AlignTac student, TTA cuts mean rotation error by 53--78\% and mean translation error by 47--72\% across all three test splits (Table~\ref{tab:main}). Better initial student predictions still yield the highest post-TTA accuracy (Table~\ref{tab:recal}, Fig.~\ref{fig:tta}), since fewer contacts fall outside the aligner's convergence basin.}

% ---------------------------------------------------------------------------
\section{Conclusion}
\label{sec:limits}
AlignTac uses a few calibrated touches to learn how to register a known object mesh directly to a tactile image. After sensor remounting, a predictor trained with AlignTac pseudo-labels and 25 calibrated touches per object achieves higher contact IoU and lower mean rotation error than one trained on the full original calibrated set. Deploying the aligner in a closed loop on the robot for active sensor calibration and extending the study to everyday objects with more diverse geometries remains exciting future work.

\setlength{\parfillskip}{0pt plus 1fil}
% Let the bibliography follow the text in the preprint.
\renewcommand{\bibfont}{\small}
\bibliographystyle{plainnat}
\bibliography{refs,rss2027_refs}

\end{document}